# Evidence for Trust: Verifiable Claims for Private AI Governance via Cryptographic Proofs

Simona Ramos
Sorbonne University (SCAI)
Paris, France

Vanesa Daza
University Pompeu Fabra (ETIC)
Barcelona, Spain

**Abstract**

This article integrates technical illustrations with governance analysis to examine the role of cryptographic primitives, particularly zero-knowledge proofs, in enabling independent and tamper-proof verification of corporate AI claims without the need to disclose proprietary information. We distinguish between the potential use of such proofs in contexts of *public governance*, where regulators and state institutions require mechanisms of oversight and compliance, and *private governance*, where industry stakeholders and users develop trust in AI systems through voluntary mechanisms. Particular attention is given to the latter, exploring how cryptographic proofs may strengthen private governance by shifting trust away from self-reporting of unverifiable commitments toward verifiable, tamper-resistant guarantees. Building on this analysis, we develop a conceptual framework for the design of cryptographic proofs that is tailored to governance-relevant needs, encompassing the consideration of AI components, intended audiences, and the timing of proof generation. More broadly, the article demonstrates how cryptographic proofs can reconfigure the foundations of trust in AI governance by offering pathways to reconcile proprietary constraints with demands for accountability and transparency.

## 1 Introduction

The artificial intelligence (AI) ecosystem has increasingly underscored the necessity of governance frameworks that align technological development with ethical and societal imperatives (Anthropic 2023). Foundational principles such as transparency, fairness, and accountability have been advanced by regulators and policymakers as mechanisms for mitigating systemic risks and cultivating public trust in AI applications. Notably, the global regulatory environment is shifting away from voluntary guidelines toward legally binding frameworks, with the European Union’s AI Act at the forefront, mandating the explicit incorporation of principles of transparency, security, and fairness into the design and deployment of AI systems (European Parliament and Council 2024). Despite these regulatory advances, persistent obstacles undermine the visibility and viability of effective implementation of regulatory mandates, particularly in proprietary “black box” AI systems. As research studies have consistently noted, black box audits alone are insufficient to secure accountability and trustworthiness in AI systems (Casper et al. 2024; Bucknall and Trager 2023; Longpre et al. 2024). Public scrutiny is further curtailed by structural barriers, including API-only access, trade secrecy protections, and the high costs of external validation (Bucknall and Trager 2023; Casper et al. 2024; Tlaie and Farrell 2025).

Concurrently, private governance has emerged as a complementary mode of oversight, with AI companies pledging commitments to fairness, security, and privacy (Anthropic 2023).Yet, a central challenge lies in cultivating trust among users and regulators (St.Clair 2019). Corporate assurances of compliance are typically derived from internal self-assessments, raising concerns about credibility and effectiveness. Voluntary disclosure mechanisms such as Model Cards and Datasheets for Datasets offer incremental improvements in transparency, but ultimately remain contingent upon the trustworthiness of their authors (Gebru, Morgenstern, Vecchione, Wortman Vaughan, et al. 2021; Mitchell et al. 2019). Moreover, firms frequently resist independent third-party audits, citing intellectual property concerns, while external evaluations remain vulnerable to cyber risks (Tlaie and Farrell 2025). Consequently, many ethical commitments risk becoming performative, serving as compliance signals or public relations strategies rather than verifiable practices (Gebru, Morgenstern, Vecchione, Vaughan, et al. 2021).

Within this context, the notion of the *’verifiable claim’* has emerged as a tool for strengthening transparency and compliance in proprietary AI systems (Brundage et al. 2020). In this article, we examine how the integration of cryptographic proofs into verifiable claims can enable independently verifiable and tamper-resistant attestations of compliance that preserve proprietary information, while enhancing credibility with regulators, users, other companies in the value chain and the general public. Arguably, such mechanisms can create avenues for private governance to move beyond merely symbolic commitments, facilitating a transition toward technically grounded and enforceable forms of transparency and accountability. In particular, this article foregrounds the potential of verifiable claims and the cryptographic afrtifacts that sustain them to recalibrate the relationship between voluntary industry self-regulation and formal oversight, advancing a new paradigm of trustworthy AI governance.

# 2 Verifiable Claims, Research Gaps and Opportunity for Private Governance

From a policy standpoint, verifiable claims are understood as statements formulated with sufficient precision to be evaluated, challenged, and trusted by external stakeholders. As noted in (Brundage et al. 2020), they are assertions for which supporting evidence and reasoning can be marshalled, whose falsifiability allows varying degrees of certainty depending on context. On the other hand, from a technical standpoint, verifiable claims denote structured, evidence-based assertions underpinned by formal mathematical or computational methods that can be independently tested, reproduced, or validated (Reuel et al. 2025). In this article, we adopt the latter interpretation, as verifiable claims operationalized through formal cryptographic proofs.

Such proofs aim to deliver concrete guarantees regarding critical aspects of AI systems, including fairness, privacy, provenance, security, and compliance (Brundage et al. 2020; Yadav et al. 2024; Peng et al. 2025; Choi et al. 2023; Waiwitlikhit et al. 2024). The growing field of cryptographic verification is therefore oriented around practical questions such as the ones described below (Ramos et al. 2025; Reuel et al. 2025):

- How can it be verified that a model was (or was not) trained on a specific dataset?
- How can it be verified that a dataset possesses certain properties, or excludes certain sensitive information?
- How can the implementation of specific safety or security measures be reliably verified?
- How can we prove that an AI model satisfies fairness constraints without revealing proprietary information?

Nevertheless, the ability to design cryptographic proofs for verifiable claims faces several well-recognized challenges. One is the translation gap: company declarations such as “our AI model is fair” are rarely expressed in forms that can be directly verified, particularly in proprietary black-box systems where critical information must remain confidential. Bridging this gap requires the creation of shared benchmarks, taxonomies, and formal specifications that map high-level ethical and policy concepts (e.g., fairness) onto concrete mathematical definitions with verifiable properties (Barocas et al. 2019; Baumann et al. 2022). A second challenge, adresssed in current research, is the enforcement gap, which emerges when claims of fairness, security, or privacy are made without corresponding evidentiary mechanisms capable of carrying legal weight (Ramos et al. 2025).

As we show in this article, despite existing challenges, applying cryptographic proofs to verifiable claims offers considerable potential for strengthening private governance. By embedding formal guarantees into corporate disclosures, AI companies can provide evidence that is independently checkable and tamper-resistant, while at the same time safeguarding proprietary information. This transformation enhances the credibility of private governance commitments by grounding them in verifiable technical evidence that can be trusted by regulators, civil society, industry stakeholders, and end users. Ultimately, a significant impact of these mechanisms lies in reinforcing the trustworthiness of private governance itself, enabling it to function as a credible complement to formal oversight.

# 3 Trust, Transparency and Private Governance

Trust in technology has become one of the defining questions of the digital age. Unlike social trust, which rests on shared norms, institutions, and interpersonal relations, trust in technology is increasingly mediated by systems whose rules and logic are encoded in software. As Lessig (1999) famously argued, “code is law”, the architecture of digital systems regulates behavior as effectively as legal frameworks, shaping what can and cannot be done (Lessig 2006). In the case of AI, this means that questions of trust extend beyond human actors to the technical infrastructures themselves, where lines of code and learning algorithms effectively exercise governance. However, trust in technology cannot simply be equated with blind reliance. As Taddeo (2010) and Botsman (2017) note, technological trust is fragile, often arising from dependency rather than assurance, and may quickly erode in the absence of credible guarantees (Taddeo 2009; Botsman 2017). One established way of generating trust is transparency—the ability of stakeholders to access, interpret, and evaluate information about how systems function. Transparency can foster accountability and help mitigate misplaced or blind trust, but on its own it is often insufficient, especially when dealing with complex models that remain opaque even when certain technically artifacts and documentations are disclosed (Ramos and Pianese 2025). This challenge is particularly pressing in the realm of private AI governance, where companies and developers increasingly act as de facto regulators by embedding their own values, norms, and enforcement mechanisms into AI systems (Anthropic 2023). In such contexts, governance is exercised not only through public institutions but also privately, shaped by the design choices and protocols of private actors, whose technical architectures condition how transparency, compliance, and trust can be realized. Building trust in AI therefore requires moving beyond surface-level transparency toward more granular forms of trust that correspond to specific components of the AI system and to the various entities involved, as discussed in Section 6. As such, establishing trust in AI requires building confidence across its foundational components, including the provenance and integrity of data, the fairness of its model, the transparency of algorithmic decision-making within its operational context, etc. (St.Clair 2019). Before exploring how cryptographic primitives can be applied to strengthen trust across different components of AI systems and among diverse stakeholders, we first outline the foundational principles of cryptography, with particular emphasis on zero-knowledge (ZK) proofs as a promising means of achieving verifiable transparency in AI without disclosing proprietary information.

# 4 Cryptography, Zero-Knowledge Proofs and Private AI Governance

Cryptographic techniques offer promising solutions to verification challenges in AI without requiring the disclosure of proprietary information. Core techniques include zero-knowledge proofs (zk-SNARKs, zk-STARKs), succinct non-interactive arguments, homomorphic encryption, secure multi-party computation (MPC), authenticated data structures such as Merkle trees and polynomial commitments, digital signatures, and tamper-evident logs. Recent surveys of ZK machine learning outline how these tools apply across the AI lifecycle (Bitan et al. 2022; Peng et al. 2025). Furthermore, research advances show how cryptographic primitives can enable privacy-preserving attestation of key AI processes—including training, inference, and evaluation (Shavit 2023; South et al. 2024;

Waiwitlikhit et al. 2024; Sun et al. 2024; Peng et al. 2025). For fairness, zero-knowledge formulations show how to certify constraints on given datasets(Yadav et al. 2024; Reuel et al. 2025).

Implementing such capabilities in practice requires careful selection among cryptographic proof systems, each with different performance and trust trade-offs. PLONK-style arithmetizations with KZG commitments provide compact proofs and fast verification under a structured reference string. AIR/FRI-based STARK systems avoid trusted setup and are better positioned for post-quantum resilience at the cost of larger proofs. Reported benchmarks indicate feasible proving and verification times, on the order of seconds to minutes, even for complex use cases (Yadav et al. 2024; Sun et al. 2024).

Beyond proof construction, regulatory scrutiny also demands reproducibility and transparency. To ensure reproducibility and evidentiary weight, implementers ought to report, for representative small, medium, and large cases, the constraint or trace size, proof size, prover and verifier runtime, peak memory, and exact hardware and software configuration. Where relevant, batching, recursion, or accumulation ought to be described together with their asymptotic and empirical effects.

Foundational lines in verifiable computing complement these approaches, including secure multi-party computation, zero-knowledge proofs, and trusted execution environments (TEE), and motivate two-step audit designs in which auditors certify a pipeline inside secure enclaves and users receive cryptographic certificates per output (Goldreich 2002; Feige et al. 1988; Sabt et al. 2015; Reuel et al. 2025). To concretize some of these technical concepts in a verification setting and to provide an illustrative governance example throughout the article, we now present a representative protocol scenario. It shows how cryptographic methods can verify claim compliance (e.g., regarding personal data) without disclosing training data, thereby establishing the principle of verifiable claims.

Consider a provider that has trained an AI system on a proprietary dataset $X$. An ethics organization suspect that $X$ may contain prohibited personal identifiers. To demonstrate compliance while preserving confidentiality, the protocol proceeds as follows:

1. **Canonical preprocessing.** The parties define a preprocessing function $f$ that normalizes the schema and the fields to be checked, and publish hashes of $f$ and of the schema for integrity.

2. **Commitment generation.** The provider computes a commitment

   $$D = \mathrm{Com}_{pp}(f(X); r)$$

   using public parameters $pp$ and randomness $r$, ensuring hiding and binding.

3. **Predicate formalization.** Compliance is encoded as a machine-readable predicate $C$. Two common instantiations are:

a. Format-based screening: compiling a catalogue of prohibited patterns into deterministic finite automata and checking all tokens in $f(X)$ inside the circuit.

   b. Register-based non-inclusion: proving $f(X) \cap S = \emptyset$ with zero-knowledge private set-intersection or accumulator-based non-membership proofs against an authoritative register $S$.

4. **Statement identifier.** The parties derive

$$sid = H(C \parallel H(f) \parallel H(\text{schema}) \parallel H(\text{columns}) \parallel catalog_version \parallel params),$$

   which binds the claim to the predicate, preprocessing, schema and column selection, the pattern-catalogue version, and protocol parameters, preventing reinterpretation or replay.

5. **Proof and verification.** The provider (e.g., an AI company) generates proof

$$\pi \leftarrow \text{Prove}_{pp}(D, sid; X, r).$$

   The ethics organization (the verifier) can now verify

$$\text{Verify}_{pp}(D, sid, \pi) \in \{\text{ok,fail}\}.$$

   The proof jointly establishes dataset linking, $\text{Com}_{pp}(f(X); r) = D$, and predicate satisfaction, $C(f(X)) = \text{ok}$.

While the scenario presented is intentionally simplified, protocols of this kind are of particular significance for private governance, as they enable verifiable assurances without requiring disclosure of sensitive or proprietary information as we discuss in detail in the following section.

# 5 Zero-Knowledge Proofs: Trust without Proprietary Information Disclosure

One of the central dilemmas in AI governance lies in the tension between transparency requirements and the protection of proprietary information (Ramos and Pianese 2025). Regulators, auditors, and the public increasingly demand evidence that AI systems meet standards of fairness, security, privacy, safety, etc. Yet, companies often resist such scrutiny on the grounds that full disclosure could compromise trade secrets, intellectual property, or privacy of datasets. This transparency challenge is especially acute in less regulated countries, where compliance is typically voluntary, and incentives to disclose may be weak. Zero-Knowledge Proofs (ZKPs) offer a powerful cryptographic technique to mitigate this tension. As described in the example above, a ZKP can enable a party (the prover) to demonstrate to another entity (the verifier) that a certain statement is true, without revealing any additional information beyond the validity of the statement itself. In the context of AI, this allows a company to prove compliance with specific requirements (e.g., that a model satisfies fairness criteria, was trained on publicly available data, does not contain personally identifiable information, etc.) without revealing the underlying information.

## 5.1 Advantages

By providing a mechanism to “trust without disclosure,” ZKP create new pathways for companies to substantiate claims, for industries to enforce evidentary mechanism, and for regulators to evaluate compliance without undermining proprietary interests. In this sense, ZKPs hold the potential to bridge the gap between corporate needs and societal demands for transparency, positioning them as a cornerstone of verifiable AI governance. As such, from the standpoint of *Private Governance*, ZKPs present several advantages:

- **Trust without Disclosure** — ZKPs can allow AI companies to substantiate claims of compliance without exposing proprietary details. This feature is crucial in an industry where intellectual property is central to competitive advantage.

- **Independent Verifiability** — Unlike self-assessments or voluntary pledges, proofs generated through ZKPs can be checked by independent auditors, experts or regulators, fostering transparency, trust and accountability.

- **Tamper-Resistance** — Because ZKPs are grounded in cryptographic formalisms, the resulting claims are resistant to manipulation, thereby reducing risks of performative or misleading disclosures.

- **Scalability in Private Governance** — ZKPs can be embedded in certification frameworks, industry standards, or compliance audits, enabling governance bodies to scale trust across large numbers of AI systems without demanding full access to proprietary assets.

## 5.2 Limitations

Despite their promise, the application of ZKPs in AI governance faces several limitations.

- **Translation Gap** — High-level normative commitments (e.g., “the model is fair”) are not trivially translatable into mathematical statements suitable for cryptographic proofs. Developing shared benchmarks and taxonomies that link policy concepts such as fairness or privacy to formal definitions remains an open challenge (Barocas et al. 2019; Baumann et al. 2022).

- **Computational Costs** — Generating ZKPs for large and complex AI models, particularly large neural networks, can be computationally expensive. While advances in zkML (zero-knowledge machine learning) are beginning to mitigate this, practical efficiency remains a barrier to widespread adoption (Peng et al. 2025).

- **Enforcement Gap** — Even if ZKPs provide technically rigorous guarantees, their legal and regulatory recognition is not yet assured (Bitan et al. 2022; Ramos et al. 2025).

Assertions of fairness, data privacy, or security may lack binding force if corresponding evidentiary mechanisms are not formally acknowledged by courts or regulators.

- **Standardization and Interoperability** — For ZKPs to become wide spread governance tools that can be also sustained before court as valid evidence, common standards and protocols are necessary (Ramos et al. 2025). Although several standardization initiatives are close to establishing standards for ZKP (Viglione 2025), the lack of widely accepted verification frameworks may keep proofs siloed, limiting their broader application.

# 6 Framework for Proof Design: Cryptographic Proofs for AI Governance

Designing cryptographic proofs with governance relevance is inherently complex, since their utility extends beyond mere computational soundness and verifiability. To be effective, such proofs must be analyzed and constructed in relation to multiple dimensions. In our framework *Cryptographic Proofs for AI Governance*, we begin by distinguishing proofs for *Public* versus *Private governance*. Each of these categories can then be further examined along three additional dimensions. The first is the *object of the proof*—the element and property of the AI system being formally verified. The second is the *audience of the proof*—the stakeholders to whom the proof is directed, which may include users, regulators, industry stakeholders and others. The third is the *timing of the proof*—whether attestations are produced *ex ante* or *ex post*. Taken together, these dimensions provide a systematic foundation for comparing proofs across governance contexts and for assessing how cryptographic primitives can be adapted to diverse needs.

## 6.1 Proofs for Public vs. Private Governance

#### *6.1.0.1 Proofs for Public Governance*

As discussed in previous work (Ramos et al. 2025), the design of cryptographic proofs for public governance must be law-anchored and regulatorily relevant. In this context, the primary object of the proof is to demonstrate compliance with statutory requirements (e.g., the GDPR’s and the AI Act’s data protection obligations). The intended audience for such proofs may include regulators and supervisory authorities, as well as users, affected individuals, and, ultimately, courts. AI-related cryptographic proofs for public governance in the EU should be closely aligned with the regulatory concept of *meaningful information*, which constitutes a cornerstone of the transparency obligations embedded across the EU’s digital regulatory frameworks (Ramos et al. 2025; European Parliament and Council 2016, 2024; Selbst and Powles 2017). For example, the GDPR anchors this concept in Articles 13, 14, 15 and 22 which obligate data controllers to provide individuals with relevant information about personal data in automated decision-making. These provisions establish a layered structure: ex-ante obligations (Articles 13–14) to inform individuals at the point of data collection about how their data will be processed, and ex-post rights (Article 15) to access information and verify the lawfulness of decisions after data processing has taken place. Cryptographic proofs can operationalize these obligations. For example, a verifiable proof of dataset provenance may satisfy *ex-ante* requirements, while a proof of non-discrimination in outcome (e.g., demonstrating whether sensitive information was used) can support individuals in contesting unfair decisions *ex-post*, thereby strengthening individual rights within the emerging frameworks of digital constitutionalism (Celeste 2022). The AI Act extends these obligations beyond personal data creating a new set of obligations for which relevant proofs can be developed (Ramos et al. 2025). In this context, verifiable proofs for public governance can reinforce institutional trust, anchoring technical attestations in binding legal frameworks.

Nevertheless, providing proofs based on mathematical soundness alone is not sufficient. For cryptographic proofs to function as instruments of public governance, they must also be communicated in ways intelligible to their intended audiences. Regulators and supervisory authorities require documentation that is both comprehensive and legally valid, while affected individuals require explanations that are accessible and understandable in their natural language (Ramos and Mannan 2022). As emphacized in a recent judgment of the Court of Justice of the European Union (CJEU), technical complexity does not absolve data controllers of their duty to provide explanations in terms that users can understand (Stibbe Law Firm 2025). Cryptographic proofs therefore cannot remain abstract or purely mathematical artifacts. They must be embedded within explanatory frameworks that link formal guarantees to legally relevant rights in an acessible and intellegent way. Otherwise, transparency through cryptographic proofs risks devolving into disclosure in form rather than in substance.

#### *6.1.0.2Proofs for Private Governance*

Proofs for private governance operate within the sphere of industry self-regulation and voluntary commitments. Unlike public governance, where legitimacy is anchored in regulatory frameworks and legal mechanisms, private governance relies on market trust, reputational credibility, and relational accountability (St.Clair 2019). In this context, cryptographic proofs can be particularly valuable, as they can enable AI companies to substantiate voluntary claims through mechanisms that are both independently verifiable and tamper-resistant, yet protective of proprietary information. For example, an AI company might use a zero-knowledge proof to demonstrate compliance with a fairness threshold in hiring algorithms or to show that sensitive data categories were excluded from training sets—without exposing model architectures or datasets themselves.

Furthermore, proofs of this type can help reinforce trust among so-called deployers, that are often organizations or developers that place AI systems on the market or integrate them into services and therefore may inherit certain liabilities and risks originating from the system itself. As noted in (Ramos and Pianese 2025), deployers often face uncertainty when relying on upstream systems of ’partialy’ open-source models (where key AI components such as training data are hidden) (Liesenfeld and Dingemanse 2024), as they need to ensure compliance without always having full visibility into information that is essential for effective inspection and auditing. Cryptographic proofs can help mitigate this uncertainty by providing verifiable assurances about critical elements and characteristics of the AI system.

Moreover, proofs deployed in private governance must be intelligible to a wide range of stakeholders, including customers, business partners, investors, industry consortia, and others. While the threshold for intelligibility may justifiably be lower when addressing expert bodies or technical entities, these proofs cannot rely solely on technical precision. If stakeholders are unable to understand what a proof guarantees or how it connects to ethical, performance or policy related assurances, the proof risks being dismissed as a symbolic gesture rather than a credible signal. For example, an “AI fairness seal” backed by a cryptographic proof will only foster trust if its meaning is conveyed in terms that non-technical actors can grasp: which dimension of fairness was evaluated, what benchmark was satisfied, and how the assurance relates to user rights or expectations. Accordingly, proofs in private governance (much like those in public governance) must operate as dual instruments. On one level, they must be computationally rigorous, safeguarding proprietary interests while evidencing technical conformity with voluntary standards. On another level, they must be communicatively transparent, translating formal guarantees into clear and actionable assurances that can be trusted by non-technical stakeholders.

## 6.2 Other Dimensions of Proofs in AI Governance: what, for whom and when

From a perspective of algorithmic transparency, the notion of a meaningful explanation is often conceptualized as comprising two distinct but complementary categories: system-level transparency and outcome-level (or case-specific) transparency (Artificial Intelligence 2018). System-level transparency refers to information about the general functioning, design, and governance of an AI system, while outcome-level transparency concerns explanations of particular decisions or outputs. Cryptographic proofs, however, do not usually fit neatly into the category of system-level transparency. Because they are designed to attest to specific properties or constraints (for example, that a dataset excludes personal identifiers) proofs often target narrowly defined specifications rather than broad system-wide explanations. As a result, system-level transparency will typically require a combination or bundle of proofs that together provide a system-level information. Nevertheless, we argue that this binary categorization (system-level vs. outcome-level transparency) do not sufice for the effective design of proofs.

Another important aspect is the mapping of relevant governance considerations onto the design of cryptographic proofs. Ensuring that a proof aligns with a verifiable claim in sufficient granularity requires its decomposition into three dimensions: the object (what element/s and characteristic/s of the system are being verified), the audience (for whom the proof is intended, such as regulators, users, or auditors), and the timing (when the proof should be generated, whether ex-ante or ex-post). This tripartite dissection allows proofs to be more aligned with governance-relevant claims. Overall, this expanded view recognizes that different stakeholders demand different forms of assurance for different elements at different points in the AI lifecycle, and that proofs must be tailored to these contexts. The Table 2 below illustrates this framework, showing how cryptographic primitives including zero-knowledge proofs (ZKPs) can be used to provide more targeted, context-sensitive guarantees that complement traditional approaches to transparency.

To understand how this fits within the broader category of Proofs for Private vs. Public Governance consider the following. Here, the *object of the proof (what is being proved)* determines whether the claim concerns data, models, compute, etc. *Public Governance Proofs* at this level demonstrate compliance with binding rules, such as GDPR requirements for data minimization, and thereby reinforce institutional trust in systems that operate under enforceable standards. By contrast, when the object of proof is addressed only through voluntary measures or internal company protocols (e.g., a self-declared fairness audit or proprietary data quality badge), the result is a *Private Governance Proof*. These proofs can be valuable in private governance frameworks, where firms and industry bodies develop their own mechanisms to signal responsibility, but their contribution to insitutional trust is limited to market and reputational trust, since they may lack legal enforceability.

# 7 From Traditional Assurances to Proofs: a Paradigm Shift.

Cryptographic proofs and in particular zero-knowledge proofs (ZKPs) introduce a new paradigm for assurances in complex systems such as AI. Traditionally, assurance has depended on third-party audits, certification bodies, and standards organizations to verify that processes and products comply with safety, fairness, or security requirements. This approach, while foundational for trust in different sectors, depends on the credibility, neutrality and expertise of the human intermediaries involved. It also often requires the disclosure of sensitive data or proprietary information, which creates barriers to transparency and trust and may expose actors to legal risks, as illustrated by the recent Deloitte court case concerning private data exposure (Schmalenberger 2025).

In general, applying cryptographic primitives to the verification of corporate AI-related claims marks a shift from trust in auditors and firms’ own assurances to trust in cryptographic proofs. In theoretical scenarios, assurance no longer relies on third-party access to sensitive data, but instead on mathematically verifiable guarantees that can be independently validated by actors (assuming sufficient technical expertise). In more realistic setting however, intermediary bodies are required to translate these technical guarantees into intelligible explanations for relevant stakeholders. As such, these proofs do not eliminate the need for public and private governance structures, but they provide those structures with new tools that can enhance accountability, transparency, and trust in AI systems and their applications.

# 8 Conclusion

This paper explores the use of cryptographic primitives, with particular attention to zero knowledge proofs, as a means of enabling independent and tamper proof verification of corporate AI claims without requiring disclosure of proprietary information. We contend that when supported by cryptographic proofs, AI related claims can establish a robust foundation for enhancing transparency and fostering trust within private AI governance. Although such mechanisms cannot replace formal regulatory oversight, they can significantly reinforce the legitimacy of self regulation by embedding verifiable evidence into corporate practices. In doing so, cryptographic proofs reorient private governance away from symbolic or performative commitments and toward practices that are demonstrable and verifiable. More broadly, these developments represent a significant step toward governance regimes that combine trustworthiness with the capacity to reconcile proprietary protections and societal expectations of accountability and transparency.